\documentclass[letterpaper,10pt,conference]{ieeeconf}
\IEEEoverridecommandlockouts
\usepackage{amsmath,amssymb}
\usepackage{booktabs}
\usepackage{cite}
\usepackage{graphicx}
\usepackage{microtype}
\usepackage{url}
\usepackage[hidelinks]{hyperref}

\title{Classification-Guided Hierarchical Visual Place Recognition for Large-Scale Aerial Localization}
\author{Xingyu Shao, Chao Chen, Liangzheng Sun, Mengfan He,\\
Minglei Li, Chunyu Li$^{*}$, and Ziyang Meng%
\thanks{$^{*}$Corresponding author: Chunyu Li.}}
\date{}

\begin{document}
\raggedbottom
\maketitle

\begin{abstract}
Visual place recognition supports aerial robot localization in GNSS-denied environments by associating current observations with a georeferenced map. Over extensive operating areas, this requires recognizing places across appearance changes while managing onboard descriptor storage. Geographic classification seeks consistent regional predictions, while individual reference matches reveal correspondences specific to the current observation. Retaining these correspondences through dense map-wide indexing, however, imposes substantial storage demands. We propose a classifier-guided hierarchical index with varying reference density for large-scale aerial visual place recognition. Geographic classification and matching against a sparse map-wide index jointly select regions for denser image retrieval, where classification also guides image ranking. This hierarchy retains adaptability to the current appearance while concentrating detailed search in a fixed number of cells, supplying reference candidates for subsequent geometric matching and pose estimation. Across five UAV query sequences, the method improves $R@20$ by 3.03--8.27 percentage points over classifier gating under the same cell-access budget, with mean recall slightly above full-gallery retrieval. On a multi-million-image gallery, a compact configuration achieves comparable recall to full-gallery retrieval with 95.8\% less descriptor storage.
\end{abstract}

\suppressfloats[t]
\begin{figure}[t]
    \centering
    \includegraphics[width=\columnwidth]{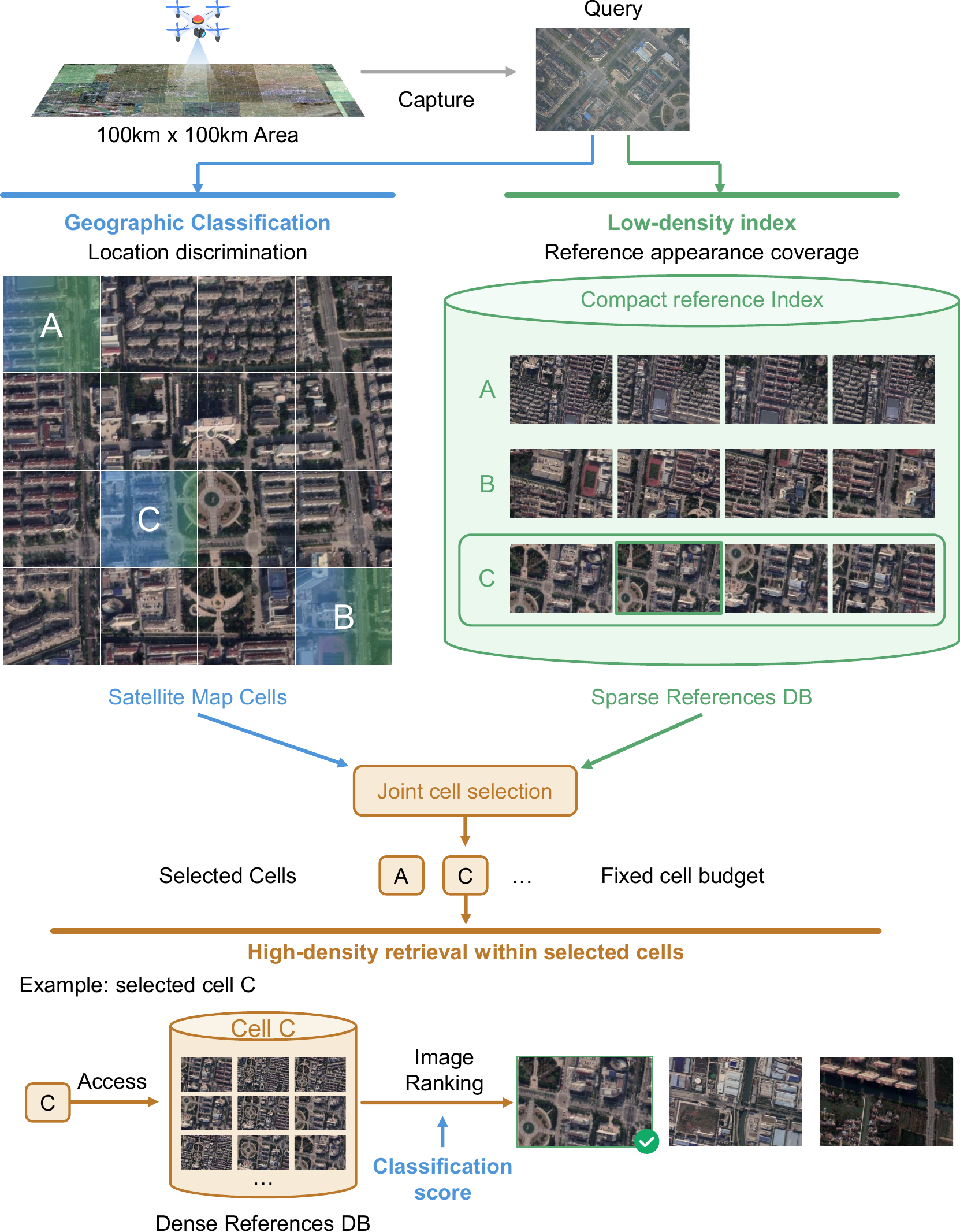}
    \caption{Classifier-guided hierarchical indexing with varying reference density. Geographic classification and sparse reference matching jointly select cells for denser image retrieval. Classification also guides image ranking within the selected regions, providing reference candidates for subsequent localization under a fixed cell-access budget.}
    \label{fig:architecture}
\end{figure}

\section{Introduction}
\label{sec:introduction}

Aerial robots support inspection, mapping, and search-and-rescue missions, where autonomous flight depends on reliable localization. GNSS-based localization becomes vulnerable when satellite signals are obstructed or disrupted. Low-cost cameras offer environmental observations that can be matched to a georeferenced map for localization in GNSS-denied environments~\cite{moskalenko2024aerialsurvey,li2025geovins}. Aerial visual place recognition (VPR) associates the current airborne observation with a corresponding location in the reference map. Reference images from that location provide a basis for subsequent geometric matching and pose estimation, making their availability important for the localization process. However, when missions span tens of thousands of square kilometers, appearance changes and similar terrain at different locations complicate place recognition~\cite{moskalenko2024aerialsurvey}. Representing extensive reference galleries also introduces substantial onboard storage demands. Large-area aerial localization therefore requires a compact map representation that supports identifying the correct location and accessing its reference observations.

To address localization over large geographic areas, classification-based approaches identify an observation's geographic cell, providing a regional estimate of its location. Their applications extend from fine-grained city-wide localization~\cite{trivigno2023divide} to even planet-scale geolocation~\cite{weyand2016planet}. Classification seeks a consistent regional identity across observations. Yet illumination, weather, and seasonal changes alter how the same region appears~\cite{moskalenko2024aerialsurvey}, and a regional judgment may not capture its correspondence with a particular reference view. An observation can therefore be difficult to classify even when a closely matching reference is available. Retrieval-based localization accesses these correspondences directly through matching with georeferenced images. Matching against suitable reference views provides adaptability to appearance changes and supplies candidates for subsequent reranking and geometric matching~\cite{moskalenko2024aerialsurvey}. As the gallery expands, however, dense image-level indexing increases descriptor storage, while similar scenes at different locations compete for the same query. Large-area aerial VPR therefore needs to retain this appearance adaptability within a compact map index.

Geographic classification seeks consistent regional predictions across appearance changes, but a regional judgment may not fully reflect how closely the query matches a particular reference image. A compact index retains individual reference observations, allowing the query to match the appearance most relevant to it. We use these matches alongside geographic classification to select regions for detailed search, preserving responsiveness to the current observation within a fixed regional access budget.

We propose a \emph{classifier-guided hierarchical index with varying reference density} for large-scale aerial VPR (Fig.~\ref{fig:architecture}). Its sparse level makes reference appearances available across the map, allowing visual matches to bring relevant regions into the search alongside geographic predictions. The denser level provides individual reference images from these regions, where geographic information continues to guide the choice of candidates. Classification guides region selection and image ranking, while reference matching retains adaptability to the appearance of the current observation. By concentrating detailed retrieval in selected regions, the hierarchy reduces map-wide descriptor storage while supplying reference candidates for subsequent localization under a fixed regional access budget.

Our contributions are:
\begin{itemize}
    \item We propose a classifier-guided hierarchy that varies reference density from sparse map-wide indexing to denser retrieval within selected regions, improving candidate recall with limited regional access.
    \item We develop a retrieval design that couples regional discrimination with appearance-adaptive matching: reference observations inform coarse region selection, and geographic predictions guide fine image ranking to retain useful candidates for subsequent localization.
    \item We evaluate the approach over operating areas on the order of ten thousand square kilometers and on the GTA-UAV and DenseUAV benchmarks. Across five UAV query sequences, it improves $R@20$ over classifier gating by 3.03--8.27 percentage points under the same cell-access budget, with mean recall slightly above full-gallery retrieval. On a multi-million-image gallery, a compact configuration achieves comparable recall to full-gallery retrieval with a 95.8\% reduction in descriptor storage.
\end{itemize}

\section{Related Work}
\label{sec:related}

\subsection{Image Matching for Aerial Place Recognition}

Image retrieval provides reference observations for visual localization through descriptors that preserve place identity across appearance changes. Learned aggregation, pooling, feature mixing, and optimal-transport aggregation map image features into representations suitable for reference comparison~\cite{arandjelovic2016netvlad,radenovic2019gem,alibey2023mixvpr,izquierdo2024salad}. Geographic supervision can support this representation: CosPlace uses classification during training to learn compact descriptors that are subsequently used for image retrieval~\cite{berton2022cosplace}.

Aerial matching further requires representations suited to aerial and satellite imagery. GeoCluster and DenseUAV address this through spatial feature aggregation and cross-view metric learning, respectively~\cite{chen2024geocluster,dai2023denseuav}, while steerable convolutional networks address orientation variation~\cite{papapetros2025lased}. Once candidate images are available, patch-level spatial matching can refine their ordering, as in Patch-NetVLAD~\cite{hausler2021patchnetvlad}. Reference comparison and subsequent spatial refinement thus operate at different levels of detail. Organizing access to suitable references connects these matching capabilities to localization over a large map.

\begin{figure*}[!t]
    \centering
    \includegraphics[width=\textwidth]{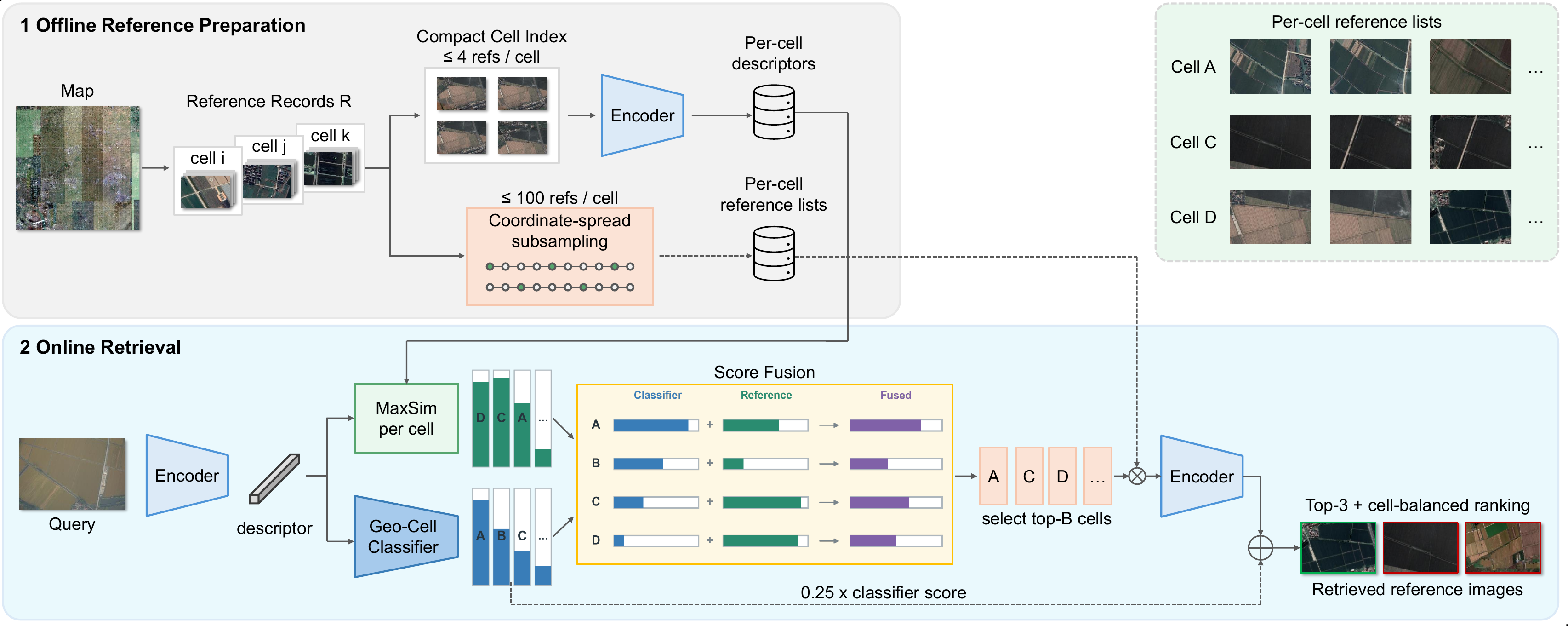}
    \caption{Reference-assisted cell selection. Offline, reference records $\mathcal{R}$ are partitioned by cell identifier (ID) to form a compact reference index and bounded per-cell reference lists. Online, one query descriptor drives independent geo-cell classifier and maximum-similarity (MaxSim) cell scores. Their normalized scores are fused by cell ID before the fixed opened-cell budget $B$ is applied. Images from the selected cells are encoded and ranked using image similarity and the raw geographic classification score. Repeated encoder glyphs denote shared weights.}
    \label{fig:detailed_pipeline}
\end{figure*}

\subsection{Hierarchical Localization and Geographic Guidance}

Hierarchical localization concentrates detailed matching on promising candidates. HF-Net uses global retrieval to obtain location hypotheses before local matching and pose estimation~\cite{sarlin2019hfnet}. CamNet separates image-based coarse retrieval from pose-based fine retrieval before relative pose regression~\cite{ding2019camnet}. In these hierarchies, an initial image search supplies candidates for a more spatially detailed stage. At large gallery sizes, approximate and compressed-domain search can accelerate candidate retrieval~\cite{johnson2021faiss}. Geographic organization additionally allows the search to be directed toward regions before accessing their individual reference images.

Geographic classification estimates location through regional predictions, as in the fine-grained city-wide classes of Divide\&Classify and the geographic cells of PlaNet~\cite{trivigno2023divide,weyand2016planet}. Such predictions can guide reference access. GeoVINS loads per-cell descriptor databases according to predicted regions for aerial localization~\cite{li2025geovins}, making region selection the entry point to image matching. Reference information can also participate in regional inference. PIGEON matches location-cluster prototypes within the classifier's top-$K$ geocells and fuses refinement and classification probabilities~\cite{haas2024pigeon}. Its prototypes refine the ordering within the proposed regions. Learned geographic prototypes and aerial embeddings can also form cell codes searched directly across the map~\cite{lindenberger2025scaling}.

These approaches place geographic information at different points in localization: regional predictions can supply a location estimate, determine which reference databases are accessed, or be refined through reference comparisons. For a hierarchy that expands from regions to images, the reference information available during region selection shapes which observations reach detailed matching. This makes the representation of each region relevant to both geographic selection and the appearance of the current query.

\subsection{Compact References for Appearance Changes}

Observations of the same region under different conditions can offer different matches to a query. Using multiple reference observations therefore involves deciding which appearances contribute to a particular search and how they are represented in storage. Bayesian Selective Fusion selects reference sets according to query relevance and probabilistically fuses their matching information~\cite{molloy2021bayesian}. HOPS bundles multiple observations into a place signature without increasing dimensionality~\cite{malone2025hops}. These approaches connect appearance coverage to query-dependent use of reference sets and compact representation of multiple observations, respectively.

Within a geographic hierarchy, compact references also provide a basis for deciding where to search in greater detail. Our sparse index retains individual reference descriptors so that a region can be evaluated through the observation most relevant to the query. These matches participate alongside classification in selecting regions, whose denser reference lists then supply image candidates. This places appearance-specific matching at the transition between map-wide regional search and detailed image retrieval, linking compact representation to the reference density used at each level.

\section{Methodology}
\label{sec:method}

We propose a classifier-guided hierarchical index that varies reference density from sparse map-wide representation to denser matching within selected regions. At the coarse level, geographic classification and compact reference matches jointly identify where detailed search should take place. At the fine level, individual images from these regions are compared with the query, with classification providing geographic guidance across regions. Fig.~\ref{fig:detailed_pipeline} illustrates the reference representation and the two levels of search.

\subsection{Hierarchical Reference Representation}

Let \(\mathcal{R}=\{(I_j,\mathbf{x}_j)\}_{j=1}^{M}\) be a gallery of \(M\) georeferenced images, where \(j\) indexes a reference record, \(I_j\) is its image, and \(\mathbf{x}_j\in\mathbb{R}^{2}\) is its position in a common metric coordinate system. The operating area is partitioned into square geographic cells. Let \(N\) denote the number of occupied cells, \(i\in\{1,\ldots,N\}\) a cell index, and \(\mathcal{R}_i\) the records assigned to cell \(i\). Given an aerial query image \(I_q\), we seek an ordered list of up to \(K\) reference images for subsequent localization, where \(K\) is the maximum output length.

The shared image encoder \(f\) includes feature aggregation and normalization. Its output dimension is \(d\), and the query descriptor is \(\mathbf{q}=f(I_q)\in\mathbb{R}^{d}\), with \(\|\mathbf{q}\|_2=1\); here, \(\|\cdot\|_2\) denotes the Euclidean norm. Geographic cell labels supervise a classifier operating on this descriptor. The encoder, classifier, and reference representation are prepared before online search.

The coarse level stores a compact descriptor set for each cell. Let \(c_i\) be the number retained in cell \(i\), and let \(\mathcal{V}_i=\{\mathbf{v}_{it}\}_{t=1}^{c_i}\), where \(t\) indexes a retained reference and \(\mathbf{v}_{it}\in\mathbb{R}^{d}\) is its unit-normalized image descriptor. Each descriptor represents an individual reference observation, allowing different queries to match different appearances of the same cell. These sets and their cell identifiers form the sparse map-wide index.

The fine level associates each cell with an ordered reference-image list \(\mathcal{L}_i\) drawn from \(\mathcal{R}_i\). Let \(L\) be the maximum length of this list, so \(|\mathcal{L}_i|\leq L\), where \(|\cdot|\) denotes the number of entries. Compact references are sampled uniformly from a coordinate-ordered list up to the prescribed capacity, retaining all references in smaller cells. The fine-level list is selected independently: cells exceeding \(L\) images are sampled uniformly in coordinate order, while smaller cells retain their original lists and ordering. The compact descriptors make every occupied cell available for coarse comparison; the selected cells then supply their image lists for denser matching.

\subsection{Coarse-Level Region Selection}

Geographic classification supplies a learned regional judgment, while the compact index measures the query's correspondence with retained reference observations. Let \(\mathbf{w}_i\in\mathbb{R}^{d}\) be the unit-normalized classification weight for cell \(i\), and let \(\mathsf{T}\) denote transpose. We assemble weights from the classifier groups by cell identity and define the classification score \(g_i(\mathbf{q})\) as

\begin{equation}
g_i(\mathbf{q})=\mathbf{q}^{\mathsf{T}}\mathbf{w}_i.
\label{eq:classification_score}
\end{equation}

The reference score \(m_i(\mathbf{q})\) is the maximum cosine similarity to that cell's compact descriptors:

\begin{equation}
m_i(\mathbf{q})=\max_{1\leq t\leq c_i}\mathbf{q}^{\mathsf{T}}\mathbf{v}_{it}.
\label{eq:maxsim}
\end{equation}

Unit normalization makes each inner product a cosine similarity. The maximum allows the reference observation most relevant to the query to determine the cell's matching score. Classification and reference matching can consequently give different rankings to the same region.

Let \(D\) be the number of cells nominated by each branch and \(B\) the number selected for detailed retrieval, with \(1\leq B\leq D\leq N\). Define the score vectors \(g(\mathbf{q})=[g_i(\mathbf{q})]_{i=1}^{N}\) and \(m(\mathbf{q})=[m_i(\mathbf{q})]_{i=1}^{N}\). The operator \(\operatorname{Top}_{D}\) returns the indices of the highest-scoring \(D\) cells, resolving ties deterministically. The branch candidate sets \(\mathcal{C}_g\) and \(\mathcal{C}_m\) are

\begin{equation}
\mathcal{C}_g=\operatorname{Top}_{D}(g(\mathbf{q})),\qquad
\mathcal{C}_m=\operatorname{Top}_{D}(m(\mathbf{q})).
\end{equation}

Joint selection operates on their union, \(\mathcal{C}=\mathcal{C}_g\cup\mathcal{C}_m\). A strong reference match can therefore bring a cell beyond the classification shortlist into consideration for detailed search.

Each branch is normalized within its own candidate set. Let \(a\) denote either score vector \(g\) or \(m\), \(a_i(\mathbf{q})\) its cell score, and \(\mathcal{C}_a\) its candidate set. Define the branch extrema as \(a_{\min}=\min_{i\in\mathcal{C}_a}a_i(\mathbf{q})\) and \(a_{\max}=\max_{i\in\mathcal{C}_a}a_i(\mathbf{q})\). The normalized score \(\widetilde{a}_i\) is

\begin{equation}
\widetilde{a}_i=
\begin{cases}
\dfrac{a_i(\mathbf{q})-a_{\min}}{a_{\max}-a_{\min}},
&i\in\mathcal{C}_a\ \text{and}\ a_{\max}>a_{\min},\\
0,&\text{otherwise}.
\end{cases}
\end{equation}

This gives normalized classification and reference scores \(\widetilde{g}_i\) and \(\widetilde{m}_i\). Let \(\lambda\in[0,1]\) weight the classification branch. The fused cell score \(s_i(\mathbf{q})\) is

\begin{equation}
s_i(\mathbf{q})=\lambda\widetilde{g}_i+(1-\lambda)\widetilde{m}_i,
\qquad i\in\mathcal{C}.
\label{eq:fusion}
\end{equation}

The selected set \(\mathcal{S}\subseteq\mathcal{C}\) contains the \(B\) highest-scoring cells. Both sources of information thus determine where the hierarchy expands to denser reference matching.

\subsection{Fine-Level Image Retrieval}

The selected cells provide the candidate reference records \(\mathcal{A}=\bigcup_{i\in\mathcal{S}}\mathcal{L}_i\). Each image \(I\) in these records is encoded as the unit-normalized descriptor \(\mathbf{r}=f(I)\in\mathbb{R}^{d}\). For an image belonging to cell \(i\), define its ranking score \(h(\mathbf{q},\mathbf{r})\) using a nonnegative classification weight \(\beta\):

\begin{equation}
h(\mathbf{q},\mathbf{r})=\mathbf{q}^{\mathsf{T}}\mathbf{r}+\beta g_i(\mathbf{q}).
\label{eq:image_score}
\end{equation}

The image similarity distinguishes individual reference matches, and the raw classification cosine score supplies geographic guidance when comparing images from different cells. Since this regional term is shared by images within a cell, their internal similarity ordering is preserved.

Candidate formation retains leading global matches while drawing further images across the selected regions. Let \(H\), with \(0\leq H\leq K\), be the maximum number of globally highest-scoring images retained in a head list. A separate cell-balanced list is formed from the per-cell image rankings. Starting at the first rank, each layer takes the image at that rank from every cell with an available entry. The layer is sorted by image score and appended until the balanced list contains \(K\) entries or all cells are exhausted. Equal scores across cells follow the cell-selection order; equal scores within a cell preserve its reference-list order.

The head list is followed by the balanced list. Scanning this sequence retains the first occurrence of each image path and ends after \(K\) unique images or the end of the sequence.

\begin{table}[!b]
\centering
\caption{Derived large-gallery evaluation sets. Occupied cells use a 200-m grid. Query sets remain separate even when they share a regional gallery.}
\label{tab:data}
\setlength{\tabcolsep}{3.8pt}
\begin{tabular}{lrrr}
\toprule
Query sequence & Gallery images & Cells & Queries \\
\midrule
Taizhou / 03 & 5,974,696 & 247,428 & 768 \\
Taizhou / 04 & 5,974,696 & 247,428 & 738 \\
Shandan / 11 & 2,442,253 & 259,296 & 590 \\
Huzhou / 08 & 14,253,424 & 243,821 & 859 \\
Huzhou / 09 & 14,253,424 & 243,821 & 766 \\
\bottomrule
\end{tabular}
\end{table}

\begin{table*}[!t]
\centering
\caption{Cross-region image retrieval at 200 m. Recall entries are $R@20$ (\%); $\Delta$ and Rec./Lost denote Global C4's gain over Classifier Top-$B$ and its recovered/lost query counts. Every hierarchical method opens $B=10$ cells. Bold recall values mark the highest value in each row, including full-gallery retrieval.}
\label{tab:regional}
\setlength{\tabcolsep}{5.0pt}
\begin{tabular}{lrrrrrr}
\toprule
Query sequence & Classifier Top-$B$ & Restricted C4 & \textbf{Global C4} & $\Delta$ & Rec./Lost & Full gallery \\
\midrule
Taizhou / 03 & 73.18 & 78.65 & \textbf{79.17} & +5.99 & 57/11 & 77.34 \\
Taizhou / 04 & 87.80 & 93.77 & 96.07 & +8.27 & 62/1 & \textbf{96.34} \\
Shandan / 11 & 88.64 & 90.68 & 92.54 & +3.90 & 25/2 & \textbf{92.88} \\
Huzhou / 08 & 63.10 & 66.01 & 66.12 & +3.03 & 37/11 & \textbf{67.64} \\
Huzhou / 09 & 67.75 & 72.45 & \textbf{72.58} & +4.83 & 58/21 & 71.80 \\
\bottomrule
\end{tabular}
\end{table*}

\subsection{Storage and Reference Access}

Let \(P=\sum_{i=1}^{N}c_i\) be the total number of compact reference descriptors. The coarse index stores \(Pd\) descriptor components together with cell identifiers. Classification weights, reference-image records, and source imagery contribute separately to storage. Online coarse scoring evaluates \(N\) classification inner products and \(P\) reference inner products, each of dimension \(d\). Joint selection considers at most \(2D\) distinct cells, after which fine retrieval encodes and ranks at most \(BL\) images.

The hierarchy therefore controls map-wide reference representation through the compact descriptor count and detailed reference access through the selected-cell count and per-cell image limit. Reference information remains available across the map, while the denser matching stage follows the regions selected for the current query.

\section{Experiments}
\label{sec:experiments}

\subsection{Experimental Setup}

We evaluate whether geographic predictions and reference matches improve candidate recall while limiting reference storage and image access. The regional evaluation uses public UAV-VisLoc queries from regions 03/04 (Taizhou), 11 (Shandan), and 08/09 (Huzhou)~\cite{xu2024uavvisloc}. Continuous, multi-temporal map imagery enlarges the reference galleries to millions of images, allowing us to examine retrieval over large operating areas. The query metadata and reference positions share a common metric coordinate system. Table~\ref{tab:data} summarizes the resulting galleries and query sequences.

\begin{figure*}[!t]
    \centering
    \includegraphics[width=0.98\textwidth]{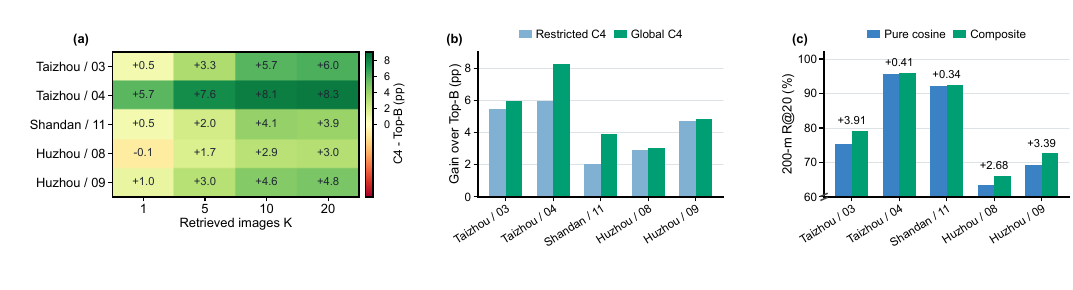}
    \caption{Cross-region evidence under the same $B=10$ cell budget. (a) Global C4 gain over Classifier Top-$B$ at four retrieval depths; cells show percentage-point differences. (b) Restricted and Global C4 gains at $R@20$; their difference includes changes in both the candidate cells and the normalization range. (c) Absolute $R@20$ with Global C4 selection fixed: Pure cosine ranks all selected images by cosine similarity; Composite adds the raw classification score and uses Top-3 retention plus cell-balanced selection. Annotations give gains in percentage points; the vertical axis in (c) is truncated at 60\%.}
    \label{fig:cross_region}
\end{figure*}

The primary metric is $R@20$ within 200\,m: a query succeeds when at least one of its first 20 returned reference images lies within this distance of the query position. This tolerance accommodates the spatial granularity of the reference gallery and the ground area covered by each image. Fig.~\ref{fig:cross_region}(a) also reports earlier retrieval depths. Paired comparisons count queries recovered and lost relative to the baseline.

All regional models use DINOv2 ViT-L/14, GeM pooling with $p=3$, and a normalized 1024-dimensional projection trained with an additive angular-margin cell classifier. Images are resized to $224\times224$, and the last two backbone blocks are fine-tuned. Models are trained separately for each regional gallery. C1 stores a normalized cell-mean descriptor, C2 stores two spherical-cluster centroids, and C4 retains up to four individual reference descriptors.

For regional C4, references are uniformly sampled from a list ordered by UTM Easting and then Northing. The independent retrieval list retains at most $L=100$ images per cell using coordinate-ordered uniform sampling.

The regional configuration uses $D=100$, $\lambda=0.5$, and $B=10$. The image-ranking scheme in Sec.~\ref{sec:method} uses $\beta=0.25$, $H=3$, and $K=20$. Within each sequence, hierarchical methods share the representation, reference lists, and ranking scheme. Fig.~\ref{fig:cross_region}(c) separately compares the complete ranking scheme with global cosine ranking under fixed Global C4 selection.

\textbf{Classifier Top-$B$} instantiates the classify-then-retrieve design of GeoVINS~\cite{li2025geovins} with the shared regional representation. \textbf{Restricted C4} is a restricted variant of our design that uses reference evidence to score cells within the classifier shortlist. \textbf{Global C4}, our principal configuration, allows classification and reference matching to nominate cells independently before score fusion. Reference-only configurations select cells using reference matches alone. Full-gallery retrieval ranks all reference images by cosine similarity using the same regional descriptors.

\subsection{Main Results}

Joint cell selection improves candidate recall across all five query sequences under the same ten-cell budget (Table~\ref{tab:regional}). Global C4 raises $R@20$ over Classifier Top-$B$ by 3.03--8.27 percentage points. Reference matching helps the hierarchy retain correct image candidates while detailed retrieval remains confined to the same number of cells.

This improvement brings the five-sequence mean recall to 81.30\%, slightly above the 81.20\% obtained by full-gallery retrieval. Selecting regions using both geographic predictions and reference matches therefore preserves the quality of the final candidate list with restricted image access. Fig.~\ref{fig:cross_region}(a) shows that the gains also extend to earlier retrieval depths.

\subsection{Geographic and Reference Information}

Reference evidence is useful both for revising the classifier shortlist and for nominating additional regions. Restricted C4 improves on classifier gating across all sequences, while Global C4 gives further gains, most visibly on Taizhou / 04 and Shandan (Fig.~\ref{fig:cross_region}(b)). Joint selection also improves recall under pure cosine image ranking, showing that better region selection contributes to the final matches before the complete ranking scheme is applied.

The Taizhou / 03 control separates the two changes introduced by Global selection. Holding the normalization range fixed while admitting reference-nominated cells improves recall; expanding the normalization range also contributes. Each step adds 0.26 percentage points in this comparison, linking the result to both candidate eligibility and cell scoring.

The reference-only and fusion-weight comparisons show that geographic predictions and reference matches both contribute useful information to cell selection. On Taizhou / 03, joint selection outperforms the reference-only configurations, and equal weighting gives the strongest C4 result among the tested weights. The classifier supplies geographic discrimination, while reference matching identifies the appearances most relevant to the query.

Once regions are selected, classification-guided scoring and cell-balanced candidate generation improve the final list (Fig.~\ref{fig:cross_region}(c)). With Global C4 selection fixed, this complete ranking scheme increases recall on every sequence, averaging 2.14 percentage points over global cosine ranking.

\subsection{Compact Reference Representation}

Retaining distinct reference appearances lets a query select the appearance most relevant to its observation. With the same C4 descriptors, maximum-similarity aggregation outperforms mean aggregation in all three evaluated regions (Table~\ref{tab:mechanism}). Preserving the strongest query--reference match therefore provides more effective cell evidence than averaging the matches across retained appearances.

\begin{table}[!htbp]
\centering
\caption{Compact reference representations and cell-score aggregation. Entries are 200-m $R@20$ (\%) with $B=10$ and $\lambda=0.5$. Reference-based rows use Global selection; bold marks the best value in each region.}
\label{tab:mechanism}
\setlength{\tabcolsep}{5.2pt}
\begin{tabular}{lrrr}
\toprule
Cell-score source & Taizhou / 03 & Shandan & Huzhou / 09 \\
\midrule
Classifier Top-$B$ & 73.18 & 88.64 & 67.75 \\
\midrule
C1 MaxSim & 77.73 & 89.66 & \textbf{73.76} \\
C2 MaxSim & 78.52 & 91.36 & 72.98 \\
C4 mean & 77.60 & 89.49 & 70.63 \\
C4 MaxSim & \textbf{79.17} & \textbf{92.54} & 72.58 \\
\bottomrule
\end{tabular}
\end{table}

Our single-descriptor C1 variant improves on classifier gating in all three regions. C4 performs best on Taizhou / 03 and Shandan, while C1 performs best on Huzhou / 09. The results establish the usefulness of a compact reference representation and show where retaining additional appearances improves cell selection.

\begin{figure*}[!t]
    \centering
    \includegraphics[width=\textwidth]{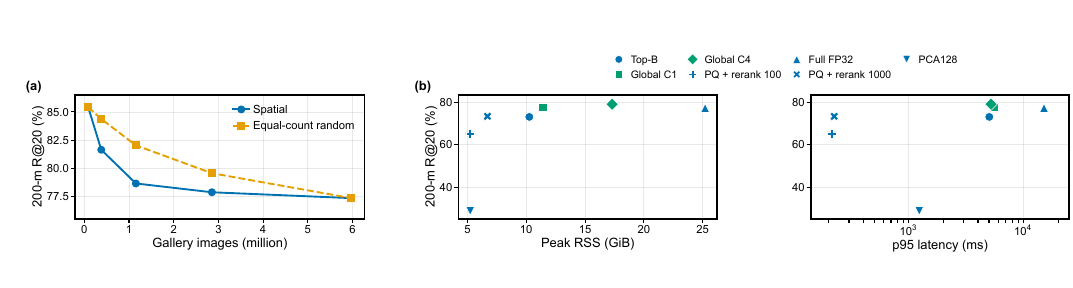}
    \caption{Gallery scale and retrieval efficiency. (a) Full-gallery recall under spatial and equal-count random gallery growth. (b) The seven methods in Table~\ref{tab:resources}, measured under shared conditions, against peak RSS and p95 latency. Green markers denote proposed variants; blue markers denote controls.}
    \label{fig:scale_resources}
\end{figure*}

\subsection{Gallery Scale and Retrieval Resources}

Gallery expansion changes the visual competition faced by each query. We hold the 768 Taizhou / 03 queries, full-gallery model, scoring rule, and ground truth fixed, and compare spatially nested galleries with equal-count random galleries (Fig.~\ref{fig:scale_resources}(a)). At intermediate sizes, spatial expansion produces lower recall than random additions of the same size. The location of the added references, as well as their number, therefore affects full-gallery retrieval. The two gallery constructions coincide at their smallest and complete sizes.

The benefit of improved selection can also be used to reduce image processing. On Taizhou / 03, Global C4 with five selected cells exceeds the recall of ten-cell classifier gating while processing 50.42\% fewer reference images.

Storage and runtime are measured on the complete Taizhou gallery using an RTX 4090 workstation. Controls include exhaustive 32-bit floating-point (FP32) retrieval, product quantization with exact reranking, and 128-dimensional principal component analysis (PCA128). Resource measurements average two fresh-process runs on the same 128 queries. Query time includes online encoding and retrieval, including selected-reference encoding for hierarchical methods; peak resident set size (RSS) includes model and index loading. All runs retain the same resident GPU service, with operating-system page caches uncontrolled.

\begin{table}[!htbp]
\centering
\caption{Quality and resources on the 5.97M-image gallery. Storage and RSS are in GiB; mean/p95 time is in seconds. Storage counts routing or gallery descriptors and indices, including FP32 reranking descriptors for PQ. Shared encoder, classifier parameters, image files, and metadata are excluded from this column; RSS measures the full process. Bold method names identify the proposed configurations.}
\label{tab:resources}
\setlength{\tabcolsep}{3pt}
\begin{tabular}{lrrrrr}
\toprule
Method & $R@20$ & Storage & RSS & Mean & p95 \\
\midrule
Classifier Top-$B$ & 73.18 & 0.000 & 10.262 & 4.137 & 5.023 \\
\textbf{Global C1} & 77.73 & 0.948 & 11.374 & 4.637 & 5.561 \\
\textbf{Global C4} & 79.17 & 3.772 & 17.306 & 4.456 & 5.202 \\
Full gallery FP32 & 77.34 & 22.792 & 25.211 & 12.259 & 15.039 \\
PQ + rerank 100 & 65.36 & 23.209 & 5.238 & 0.183 & 0.212 \\
PQ + rerank 1000 & 73.44 & 23.209 & 6.700 & 0.198 & 0.223 \\
PCA128 & 28.78 & 1.424 & 5.240 & 1.074 & 1.232 \\
\bottomrule
\end{tabular}
\end{table}

The compact index preserves full-gallery-level recall with substantially less descriptor storage (Table~\ref{tab:resources}). Global C1 requires 0.948\,GiB compared with 22.792\,GiB for full-gallery retrieval, a reduction of 95.8\%. Global C4 achieves higher recall than full-gallery FP32 retrieval while retaining a smaller descriptor store. These results show that reference evidence can guide selection across the map without maintaining a full image-level descriptor store.

Table~\ref{tab:resources} also shows lower peak process memory and query latency than exhaustive FP32 retrieval. The PQ controls offer faster search, while Global C1 and C4 provide higher recall with smaller descriptor stores. PCA128 reduces storage but loses substantial retrieval accuracy. Compact cell representations therefore preserve useful reference information that is not retained by this dimensional-reduction control.

\subsection{Public Aerial Benchmarks}

We evaluate coarse region selection with frozen visual representations on two public aerial benchmarks, using global cosine ranking within the selected cells for the main comparisons.

\textit{GTA-UAV.} We use the official Game4Loc same-area drone-to-satellite split~\cite{ji2025game4loc}: 3,443 test queries, 14,640 satellite references, and 2,104 occupied 200-m cells. The official ViT-B encoder provides 768-dimensional descriptors at $384\times384$. A cosine classifier is trained from the satellite and training-drone descriptors, and classifier-dependent results are averaged over three seeds.

We retain $B=10$, $D=100$, and $\lambda=0.5$. C4 uses coordinate farthest-point sampling, and all cached image descriptors in selected cells are ranked globally. Table~\ref{tab:gta} compares cosine ranking with the addition of 0.25 times the cell-selection score: the min--max-normalized classification score for Classifier Top-$B$, the normalized reference score for Reference-only C1, and the fused score for Restricted and Global configurations. Recall and mean average precision (mAP) follow the official positive pairs, with unreturned positives receiving zero credit.

\begin{table}[!htbp]
\centering
\caption{GTA-UAV same-area results, averaged over three classifier seeds. Paired entries are $R@1$/mAP (\%). Refs is the mean number of candidate images per query; it excludes cell-selection comparisons. Bold method names identify the proposed configurations.}
\label{tab:gta}
\setlength{\tabcolsep}{3.5pt}
\begin{tabular}{lrrr}
\toprule
Method & Cosine & \shortstack{Cell-score\\addition} & Refs \\
\midrule
Full gallery & 91.11/94.81 & --- & 14,640 \\
Classifier Top-$B$ & 91.21/94.91 & 89.35/93.53 & 74.04 \\
Reference-only C1 & 89.98/93.46 & 82.28/88.30 & 73.02 \\
Restricted C1 & 91.12/94.82 & 88.73/93.21 & 73.18 \\
\textbf{Global C1} & 91.12/94.81 & 87.48/92.39 & 73.12 \\
\textbf{Global C4} & 91.14/94.84 & 88.62/93.27 & 71.78 \\
\bottomrule
\end{tabular}
\end{table}

With pure cosine ranking, Global C1 and C4 retain recall and mAP close to full-gallery retrieval while ranking about 0.5\% of its reference images. Adding the fused cell score lowers recall for the Global configurations, making pure cosine ranking the more effective choice for these frozen features. This benchmark demonstrates retrieval from a small candidate subset with another visual representation.

\textit{DenseUAV.} The real-world evaluation uses 2,331 drone queries and 18,198 satellite images spanning 3,033 locations~\cite{dai2023denseuav}. We form 601 occupied 50-m cells and train a cosine classifier with the gallery and 6,768 training-drone descriptors. All methods share a public 512-dimensional ViT-S/224 representation, $B=10$, $D=100$, and $\lambda=0.5$. C4 uses coordinate farthest-point sampling. Retrieval ranks all cached descriptors in the selected cells by global cosine similarity. Classifier-dependent results are averaged over three seeds; statistical resampling groups the three flight heights at each of the 777 query locations.

\begin{table}[!htbp]
\centering
\caption{Real-data validation under the same opened-cell budget. DenseUAV entries are recall (\%); Refs is the mean number of reference images ranked per query. Bold values mark the highest displayed recall among hierarchical methods, including ties.}
\label{tab:denseuav}
\setlength{\tabcolsep}{3.2pt}
\begin{tabular}{lrrrrr}
\toprule
Method & $R@1$ & $R@5$ & $R@10$ & $R@20$ & Refs \\
\midrule
Full gallery & 82.93 & 95.62 & 97.98 & 99.01 & 18,198.0 \\
\midrule
Classifier Top-$B$ & \textbf{82.73} & 94.14 & 95.88 & 96.63 & 329.5 \\
Reference-only C1 & 80.57 & 91.98 & 93.95 & 94.81 & 295.7 \\
Reference-only C4 & 77.73 & 88.93 & 90.73 & 91.63 & 315.8 \\
Restricted C4 & \textbf{82.73} & \textbf{94.81} & \textbf{96.85} & 97.81 & 322.8 \\
Global C1 & 82.38 & 94.17 & 96.18 & 97.04 & 315.2 \\
Global C4 & 82.65 & 94.74 & 96.80 & \textbf{97.85} & 320.7 \\
C4 mean & 81.27 & 92.61 & 94.39 & 95.21 & 289.3 \\
\bottomrule
\end{tabular}
\end{table}

On DenseUAV, both Restricted C4 and Global C4 improve candidate recall over classifier gating, demonstrating the benefit of reference-assisted region selection (Table~\ref{tab:denseuav}). Global C4 achieves the highest $R@20$ among the hierarchical configurations while ranking 1.76\% of the gallery, with gains over classifier gating for all three trained classifiers. The advantage of maximum over mean aggregation also carries over, supporting query-dependent appearance selection with real aerial imagery and another representation.
\section{Discussion}
\label{sec:discussion}

Geographic classification and reference matching describe location at different levels. Classification seeks a regional identity that remains consistent across appearances, while an individual reference supplies a specific visual correspondence with the current observation. A cell can contain a useful match even when its learned regional score is low. Preserving reference observations in the coarse index allows that correspondence to influence where detailed search takes place. The resulting adaptability comes from matching the query to relevant appearances retained in the map. At the fine level, regional information also gives spatial context to the comparison of visually similar images, connecting the choice of a region to the choice of a reference within it.

Varying reference density gives this relationship a practical form for onboard localization. A sparse representation keeps reference appearances available over the operating area, and denser access concentrates image matching in regions supported by the current query. The amount of appearance information retained across the map and the extent of detailed search can consequently be chosen separately. Additional compact references enrich the observations available for regional matching, while the selected-cell count controls how broadly the fine level accesses reference images. This organization links the use of onboard descriptor storage to the geographic extent and appearance content needed at each level of localization.

For an aerial robot, candidate generation connects recognition over an extensive map to the local correspondences needed for positioning. Retaining a suitable reference image gives subsequent reranking and geometric matching an opportunity to establish those correspondences and estimate pose. The relevance of a regional prediction and the visual suitability of a reference image both matter to this process: the former guides where to search, and the latter supplies an observation that can be matched in detail.

\section{Conclusion}
\label{sec:conclusion}

We presented a classifier-guided hierarchy with varying reference density for large-scale aerial VPR. Compact reference appearances complement geographic predictions during cell selection, and classification scores guide image ranking within the selected regions. This allows reference matches beyond the classifier shortlist to contribute to the final candidates while keeping detailed retrieval within a fixed cell budget. The regional experiments demonstrate improved candidate recall over classifier gating and recall comparable to full-gallery retrieval with substantially less descriptor storage. Evaluations on public aerial benchmarks extend the study to other visual representations. The framework provides reference candidates for subsequent aerial localization through map-wide region selection and selective image retrieval.

\renewcommand{\baselinestretch}{0.95}\selectfont
\bibliographystyle{IEEEtran}
\bibliography{references}

\end{document}